\documentclass[10pt,twocolumn,letterpaper]{article}
\usepackage[pagenumbers]{cvpr}

\usepackage[T1]{fontenc}
\usepackage{bm,array,algorithmic,multirow}
\newcommand{\R}{\mathbb{R}}
\newcommand{\norm}[1]{\left\lVert #1\right\rVert}
\newcommand{\pos}[1]{\left[#1\right]_+}

\newcommand{\diag}{\operatorname{diag}}

\newcommand{\experimentfigure}[2]{%
  \IfFileExists{figures/experiments/#1}{%
    \includegraphics[width=\linewidth]{figures/experiments/#1}%
  }{%
    \fbox{\begin{minipage}[c][#2][c]{0.94\linewidth}
      \centering
      Experimental figure reserved\par
      \texttt{\detokenize{#1}}\par
      Replace this panel with the completed figure.
    \end{minipage}}%
  }%
}

\definecolor{cvprblue}{rgb}{0.21,0.49,0.74}
\usepackage[pagebackref,breaklinks,colorlinks,allcolors=cvprblue]{hyperref}

\title{PRESS-AD: PCA Residuals for Encoder Supervision and Scoring in Few-Shot Industrial Anomaly Detection}
\author{%
Bang An\textsuperscript{1}\quad
Yuhang Liu\textsuperscript{1}\quad
Bingyang Guo\textsuperscript{2}\quad
Jianing Duan\textsuperscript{1}\quad
Haoyuan Li\textsuperscript{1}\quad
Ruiyun Yu\textsuperscript{1}\\[5pt]
{\normalsize \textsuperscript{1}Northeastern University}
{\normalsize \textsuperscript{2}Institute of AI for Industries}
}

\hypersetup{pdftitle={PRESS-AD: PCA Residuals for Encoder Supervision and Scoring in Few-Shot Industrial Anomaly Detection},pdfauthor={}}

\begin{document}
\maketitle
\begin{abstract}
Anomaly supervised few shot industrial anomaly detection aims to detect and localize defects from scarce normal images and pixel-annotated anomalies.
With limited supervision, neural detection heads risk overfitting to observed defects, whereas frozen-feature statistical detectors cannot adapt their representations to defect annotations. We propose PCA Residuals for Encoder Supervision and Scoring (PRESS-AD), which uses a principal component analysis (PCA) residual score fitted to normal features as a shared criterion for supervised feature adaptation and anomaly detection, without a separate learned detection head.
Regularized residual whitening provides variance-aware scores and feature gradients for mask-supervised low-rank adaptation with fixed PCA statistics, while normal-only PCA refitting updates the reference as features evolve.
Extensive experiments on MVTec-AD and VisA demonstrate that PRESS-AD achieves state-of-the-art detection and localization under matched few-shot supervision budgets, attaining image-level/pixel-level AUROCs of 99.18\%/99.33\% and 98.53\%/99.75\%, respectively.
Code will be made publicly available upon acceptance.
\end{abstract}

\section{Introduction}
\label{sec:introduction}

Industrial anomaly detection identifies defective products and localizes defect regions to support automated visual inspection~\cite{mvtec,visa,pang_ad_review}.
During the deployment of a new product or production line, only a small collection of normal images and a few annotated defects may be available~\cite{arcad}.
This motivates anomaly supervised few-shot industrial anomaly detection: learning to detect and localize defects when both normal references and anomaly annotations are scarce.
We use an $(n_{\mathrm N},n_{\mathrm A})$-shot training protocol with $n_{\mathrm N}$ normal and $n_{\mathrm A}$ pixel-annotated anomalous images per category.
\begin{figure}[t]
\centering
\includegraphics[width=\linewidth,pagebox=cropbox]{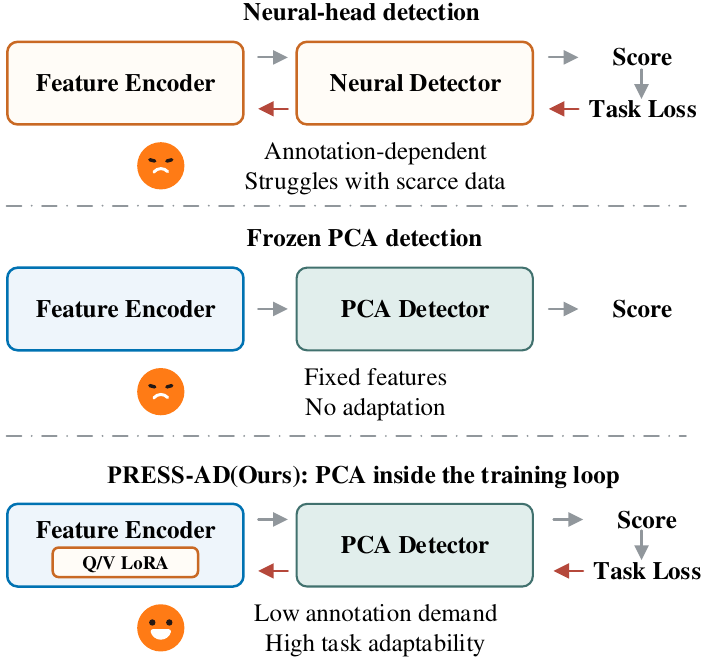}
\caption{\textbf{Three detection paradigms under scarce supervision.}
Neural-head detection learns an annotation-dependent decision function that can overfit observed defects.
Frozen PCA detection models normal variation but cannot adapt its features to defect supervision.
PRESS-AD uses the same normal-fitted PCA residual for scoring and supervised feature adaptation through low-rank adapters in query/value projections.
}
\label{fig:teaser}
\end{figure}

Existing detection paradigms face complementary limitations under scarce supervision (Fig.~\ref{fig:teaser}).
Supervised neural detection heads learn an annotation-dependent decision function, but a few observed defects can bias this function toward their appearances and increase the risk of overfitting~\cite{dra,arcad}.
Statistical detectors instead model normality through patch matching or principal component analysis (PCA) on frozen pretrained features, without task-specific gradient updates~\cite{spade,patchcore,anomalydino,subspacead}.
Their fixed representations cannot adapt to defect supervision.
The challenge is therefore to adapt pretrained features using only a few defect masks so that defective patches are easier to distinguish from normal ones.

To address this challenge, we propose PCA Residuals for Encoder Supervision and Scoring (PRESS-AD), a PCA-based framework for anomaly-supervised few-shot industrial anomaly detection.
PRESS-AD uses a statistical residual criterion fitted to normal features to guide defect-supervised encoder adaptation and score anomalies, without a separate neural detection head (Fig.~\ref{fig:teaser}).
We first fit PCA to normal patch features and score anomalies using deviations outside the retained normal subspace.
Regularized whitening gives greater weight to residual directions with lower normal variance, measuring deviations relative to normal variability.
With the PCA statistics fixed, the score is differentiable with respect to patch features, providing gradients along residual directions to guide encoder updates.
This allows defect supervision to guide encoder adaptation through the same score used for anomaly detection.
With only a few annotated defects, fine-tuning the full encoder risks overfitting to their specific appearances.
We therefore restrict adaptation to low-rank updates in the pretrained encoder's query and value projections~\cite{lora}, keeping all remaining encoder weights frozen.
Using normal support images and pixel-annotated anomalies, we optimize a residual objective that suppresses normal patch scores, penalizes annotated defect scores below a margin, and encourages a gap between mean normal and defect scores.
A feature anchor further penalizes directional drift of the adapted features from their frozen pretrained counterparts.

To keep the normal reference consistent with the adapted features, PRESS-AD alternates adapter training with normal-only PCA refitting.
Within each epoch, the PCA state remains fixed while the adapters are optimized.
After each epoch, PCA is refitted to normal features from the updated encoder, outside backpropagation.
A separate validation set selects the adapters together with their corresponding PCA state for inference.
At inference, the selected encoder and its matched PCA state use the same residual criterion to score image patches.
These scores form an anomaly map for localization and are aggregated into an image-level score for detection.
Extensive experiments on MVTec-AD~\cite{mvtec} and VisA~\cite{visa} demonstrate the effectiveness of PRESS-AD.
Ablation studies and qualitative analyses further examine the roles of feature adaptation and residual whitening.
Our contributions are as follows:
\begin{itemize}
\item We propose PRESS-AD, a PCA-based framework for anomaly supervised few shot industrial anomaly detection that learns from scarce defect annotations without the need for a separate neural detection head.
\item We formulate a PCA residual score shared by encoder adaptation and anomaly scoring. With PCA statistics fixed, the score provides feature gradients along residual directions. In both stages, regularized whitening gives greater weight to directions with lower normal variance.
\item We keep the PCA reference aligned with the evolving features by holding it fixed during each epoch of adapter training and refitting it afterward using updated normal features. A feature anchor penalizes changes in feature direction relative to the frozen pretrained representation.
\item Extensive experiments under matched $(n_{\mathrm N},n_{\mathrm A})$-shot supervision show that PRESS-AD achieves state-of-the-art performance in both anomaly detection and defect localization on the MVTec-AD and VisA benchmarks.
\end{itemize}

\begin{figure*}[t]
\centering
\includegraphics[width=\textwidth,pagebox=cropbox]{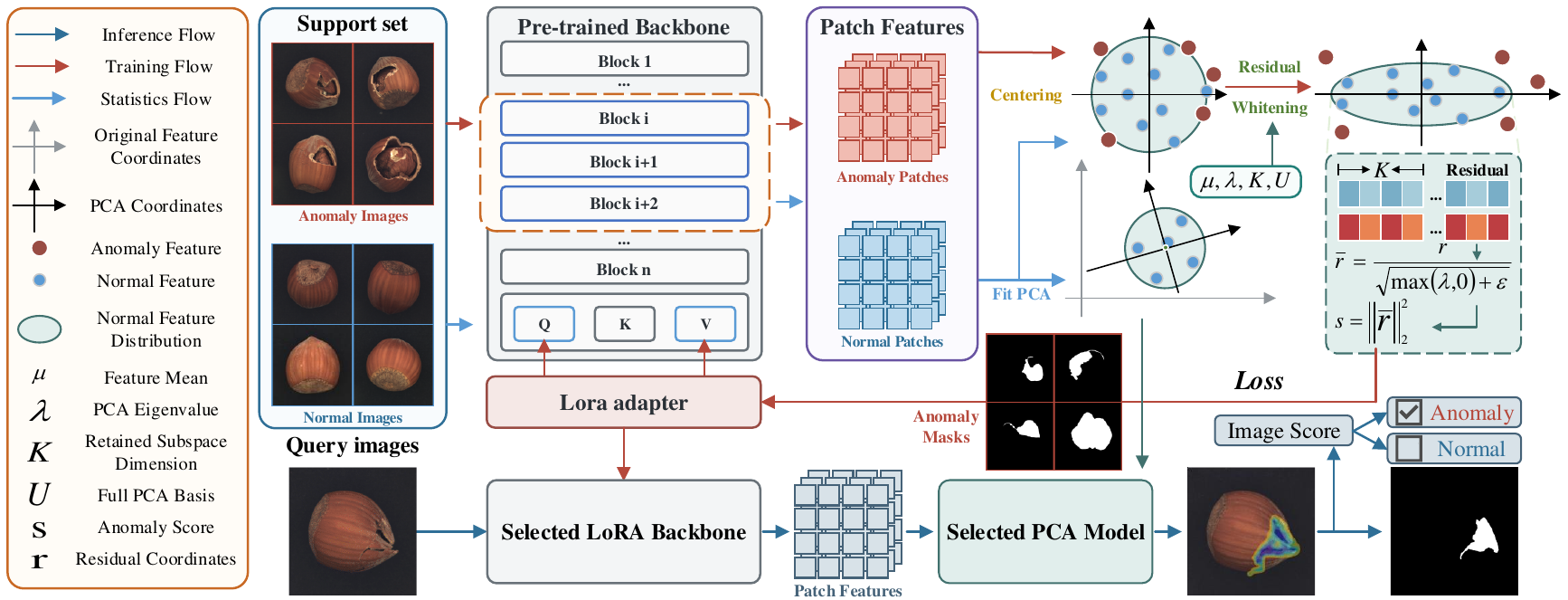}
\caption{\textbf{PRESS-AD overview.}
A normal PCA reference defines a shared residual criterion
for feature adaptation and anomaly detection.
\emph{Training Flow:}
Defect masks supervise query/value LoRA updates through whitened
residual scores, while pretrained weights and PCA statistics remain fixed.
\emph{Statistics Flow:}
PCA is fitted exclusively to normal support features and refitted
after each epoch, outside backpropagation.
\emph{Inference Flow:}
The selected encoder and its matched PCA state produce an anomaly
map and an image score.
}
\label{fig:framework}
\end{figure*}

\section{Related Work}
\label{sec:related}

\subsection{Few-Shot Industrial Anomaly Detection}
Few-shot industrial anomaly detection methods differ in their use of target defect annotations.
Without these annotations, methods use pretrained visual or semantic knowledge to model normal appearance~\cite{padim,fastrecon}.
PatchCore and AnomalyDINO match patch features to normal references~\cite{patchcore,anomalydino}, while SubspaceAD models normal features with a compact subspace~\cite{subspacead}.
WinCLIP+ combines text prompts with normal visual references~\cite{winclip}, and PromptAD learns its prompts using only normal training images~\cite{promptad}.

Anomaly-supervised methods use annotated defects to help distinguish normal from anomalous samples~\cite{devnet_fewshot,ahl,dpdl}.
BGAD guides discriminative learning with a boundary derived from the normal feature distribution~\cite{bgad}.
DRA learns separate scoring heads for different sources of anomaly supervision to help detect unseen defect types~\cite{dra}.
ArcAD calibrates reconstruction using normal prototypes and supervision from real and synthetic defects~\cite{arcad}.

The original protocols do not all restrict both normal and anomalous training sets to a few images per category~\cite{bgad,dra,arcad}.
We compare these methods under a common $(n_{\mathrm N},n_{\mathrm A})$-shot training protocol.
With limited training images of both types, learning a task-specific scoring or reconstruction module can be difficult.
PRESS-AD uses defect masks to guide adaptation through a statistical anomaly score without a separate neural detection head.

\subsection{Anomaly Scoring with PCA}
PCA provides a reference for measuring deviations by identifying orthogonal directions of normal feature variation~\cite{pca_review,shyu_pca}.
SubspaceAD fits a normal subspace to frozen pretrained patch features and detects and localizes anomalies using the resulting reconstruction residuals~\cite{subspacead}.

An unweighted residual norm treats deviations of the same magnitude equally, even when normal features vary more in some directions than in others.
Negated PCA (NPCA) scores whitened deep features along the directions with the smallest covariance eigenvalues~\cite{npca}.
Whitening gives a larger contribution to the same deviation along a direction in which normal features vary less~\cite{shyu_pca,npca}.

Neither SubspaceAD nor NPCA uses its anomaly score to adapt features under defect mask supervision.
PANDA studies stopping and regularization strategies to limit feature deterioration during adaptation~\cite{panda}.
In a PCA detector, adaptation also changes the normal features used to fit the statistical reference.
PRESS-AD uses defect masks to guide adaptation through the PCA residual score and refits the reference using only updated normal features.

\section{Method}
\label{sec:method}
PRESS-AD uses a normal PCA reference both to score patches and to guide feature adaptation (Fig.~\ref{fig:framework}).
For each category, the fixed support sets are $\mathcal D_{\mathrm N}=\{I_i^{\mathrm N}\}_{i=1}^{n_{\mathrm N}}$ and $\mathcal D_{\mathrm A}=\{(I_j^{\mathrm A},M_j^{\mathrm A})\}_{j=1}^{n_{\mathrm A}}$, containing normal and anomalous images, respectively.
Here $I$ denotes an image, $M$ a binary defect mask, and $n_{\mathrm N},n_{\mathrm A}$ the unique training image counts.
A separate set $\mathcal D_{\mathrm V}$ contains $n_{\mathrm V}$ masked anomalous images for model selection; $\mathcal D_{\mathrm T}$ is the test set.
All four sets are image-disjoint, and support identities remain fixed throughout training.
Only $\mathcal D_{\mathrm N}$ fits PCA; both support sets train the adapters under the $(n_{\mathrm N},n_{\mathrm A})$-shot protocol.
Validation annotations are counted separately from training support.

\subsection{Patch Features and Adaptation}
\label{sec:features}
A pretrained encoder maps a square image of side length $L$ to $P=(L/p_0)^2$ spatial tokens, where $p_0$ is the patch side length and divides $L$.
Each patch feature averages corresponding tokens over a nonempty state index set $\mathcal I$:
\begin{equation}
\bm z_\theta(I,p)=\frac{1}{|\mathcal I|}\sum_{\ell\in\mathcal I}\bm h^\ell_\theta(I,p)\in\R^d,
\label{eq:features}
\end{equation}
where $\bm h^\ell_\theta(I,p)$ is the token at spatial index $p\in\{1,\ldots,P\}$ in state $\ell$, $d$ is the feature dimension, and $\theta$ denotes adapter parameters.
Here $|\cdot|$ denotes set size.

To limit the trainable parameter count under scarce supervision, we use LoRA~\cite{lora} in the encoder's query/value projections.
For projection $a$, the adapted weight is
\begin{equation}
W_a=W_a^0+\frac{\alpha}{r_{\mathrm L}}B_aA_a,
\label{eq:lora}
\end{equation}
where $W_a^0\in\R^{d_a^{\rm out}\times d_a^{\rm in}}$ is the frozen pretrained weight, with input/output dimensions $d_a^{\rm in},d_a^{\rm out}$.
The factors $A_a\in\R^{r_{\mathrm L}\times d_a^{\rm in}}$ and $B_a\in\R^{d_a^{\rm out}\times r_{\mathrm L}}$ use rank parameter $r_{\mathrm L}$ and scale $\alpha>0$.
Only $\theta=\{A_a,B_a\}_a$ is optimized; all other encoder parameters remain frozen.
The initial adapters $\theta^{(0)}$ give zero effective weight updates.

Equation~\eqref{eq:lora} restricts each weight update to rank at most $r_{\mathrm L}$ and uses $r_{\mathrm L}(d_a^{\rm in}+d_a^{\rm out})$ trainable parameters instead of $d_a^{\rm in}d_a^{\rm out}$ for a full projection.
Encoder adaptation is restricted, while anomaly scoring remains statistical.

\subsection{A Shared PCA Residual Criterion}
\label{sec:metric}
With the encoder fixed, two passes over original and randomly rotated normal support views estimate a mean $\bm\mu\in\R^d$ and moment matrix $C\in\R^{d\times d}$:
\begin{align}
\bm\mu&=\frac{1}{m}\sum_{b=1}^{m}\bm z_b^{(1)},\nonumber\\
C&=\frac{1}{m-1}\sum_{b=1}^{m}(\bm z_b^{(2)}-\bm\mu)(\bm z_b^{(2)}-\bm\mu)^\top,
\label{eq:normal-moments}
\end{align}
Each pass contains $m>1$ features; $\bm z_b^{(1)},\bm z_b^{(2)}$ denote feature $b$ from the first and second passes.
Resampled rotations make $C$ a second-pass moment about the first-pass mean:
\begin{equation}
C=U\Lambda U^\top,\qquad \Lambda=\diag(\lambda_1,\ldots,\lambda_d),
\label{eq:pca}
\end{equation}
where $U=[\bm u_1,\ldots,\bm u_d]\in\R^{d\times d}$ has orthonormal eigenvectors $\bm u_i$, $\lambda_1\geq\cdots\geq\lambda_d$ are the corresponding eigenvalues, and $\diag$ forms a diagonal matrix.
The smallest $K$ explaining at least fraction $\tau\in(0,1)$ of total variation defines the normal subspace; $U_\perp=[\bm u_{K+1},\ldots,\bm u_d]\in\R^{d\times(d-K)}$ spans its residual complement.
We assume nonzero total variation and $K<d$.

To account for unequal normal variances, we center $\bm z=\bm z_\theta(I,p)$ and whiten its residual coordinates:
\begin{align}
\bm r(\bm z)&=U_\perp^\top(\bm z-\bm\mu)\in\R^{d-K},\label{eq:residual}\\
\bar{\bm r}(\bm z)&=D_\perp^{1/2}\bm r(\bm z),
\label{eq:whitening}
\end{align}
where $\bm r$ and $\bar{\bm r}$ are the residual and whitened coordinates.
Here $D_\perp=\diag(w_{K+1},\ldots,w_d)$ contains regularized inverse-variance weights $w_i=[\max(\lambda_i,0)+\varepsilon]^{-1}$; $\varepsilon>0$ regularizes small eigenvalues, and clipping handles negative roundoff.
The anomaly score is
\begin{equation}
s(\bm z;\Psi)=\norm{\bar{\bm r}(\bm z)}_2^2
=\sum_{i=K+1}^{d}w_i[\bm u_i^\top(\bm z-\bm\mu)]^2,
\label{eq:score}
\end{equation}
where $\Psi=(\bm\mu,U,\Lambda,K)$ is the fitted PCA state and $\|\cdot\|_2$ denotes the Euclidean norm.

For fixed $\Psi$, the residual weighting matrix $H=U_\perp D_\perp U_\perp^\top\in\R^{d\times d}$ gives the score gradient
\begin{equation}
\nabla_{\bm z}s(\bm z;\Psi)=2H(\bm z-\bm\mu).
\label{eq:feature-gradient}
\end{equation}
Since $H\bm u_i=0$ for $i\leq K$, only residual directions contribute to this score gradient; for $i>K$, curvature is $2w_i\leq2/\varepsilon$.
Whitening thus shapes both scoring and feature learning, with bounded curvature.
Backpropagation carries this feature gradient to the adapters.

\subsection{Residual-Guided Adaptation and Refitting}
\label{sec:adaptation}
We alternate adapter updates with normal-only PCA refitting over $E$ training epochs.
At epoch $t\in\{1,\ldots,E\}$, we normalize scores as
\begin{equation}
\widetilde s_t(I,p)=\frac{s(\bm z_\theta(I,p);\Psi^{(t-1)})}{c_t}.
\label{eq:normalized-score}
\end{equation}
Here $c_t>0$ is the 95th-percentile score over unaugmented normal support tokens under $(\theta^{(t-1)},\Psi^{(t-1)})$, floored at $\delta_s>0$.
Both $c_t$ and $\Psi^{(t-1)}$ remain fixed within the epoch.

Each epoch pairs shuffled normal and anomalous minibatches, cycling the shorter stream; $\mathcal B_{\mathrm N},\mathcal B_{\mathrm A}$ contain their image--token pairs.
Nearest-neighbor mask resizing to $L\times L$ and area averaging on the patch grid give defect coverage.
Pairs in $\mathcal B_{\mathrm A}$ with coverage at least $\eta\in(0,1]$ form $\mathcal B_{\mathrm A}^+$; empty-positive batches are skipped.
Mean normalized scores $\bar s_{\mathrm N},\bar s_{\mathrm A}$ over $\mathcal B_{\mathrm N},\mathcal B_{\mathrm A}^+$ define the residual losses:
\begin{align}
\mathcal L_{\mathrm N}&=\bar s_{\mathrm N},\nonumber\\
\mathcal L_{\mathrm A}&=\frac{1}{|\mathcal B_{\mathrm A}^+|}\sum_{(I,p)\in\mathcal B_{\mathrm A}^+}
\pos{m_{\mathrm A}-\widetilde s_t(I,p)},\nonumber\\
\mathcal L_{\mathrm G}&=\pos{m_{\mathrm G}+\bar s_{\mathrm N}-\bar s_{\mathrm A}},
\label{eq:residual-losses}
\end{align}
Here $[x]_+=\max(x,0)$ and $m_{\mathrm A},m_{\mathrm G}>0$ are margins.
The terms suppress normal responses, penalize defect scores below $m_{\mathrm A}$, and encourage a mean gap of $m_{\mathrm G}$, respectively.
Normal residual targets apply only to normal images.

To constrain feature directions beyond the residual objective, we anchor them to $\bm z_{\rm ref}(I,p)$, cached from the same support images with adapters disabled:
\begin{equation}
\mathcal L_{\mathrm F}=\frac{1}{2d}\sum_{X\in\{\mathrm N,\mathrm A\}}\frac{1}{|\mathcal B_X|}
\sum_{(I,p)\in\mathcal B_X}\norm{\widehat{\bm z}_\theta-\widehat{\bm z}_{\rm ref}}_2^2.
\label{eq:anchor}
\end{equation}
Here $\widehat{\bm z}=\bm z/\max(\norm{\bm z}_2,\delta_f)$ with floor $\delta_f>0$; both features are evaluated at $(I,p)$.
The index $X$ selects each full token set, including unmarked anomaly-image regions, and $1/(2d)$ averages coordinates and weights both streams equally.
The full objective is
\begin{equation}
\mathcal L=\mathcal L_{\mathrm N}+\mathcal L_{\mathrm A}
+\omega_{\mathrm G}\mathcal L_{\mathrm G}+\omega_{\mathrm F}\mathcal L_{\mathrm F},
\label{eq:loss}
\end{equation}
where $\omega_{\mathrm G},\omega_{\mathrm F}\geq0$ balance the gap and feature losses.

After fitting $\Psi^{(0)}$ with the initial encoder, AdamW~\cite{adamw} updates $\theta$ using Eq.~\eqref{eq:loss} within each epoch.
After epoch $t$, updated adapters $\theta^{(t)}$ provide normal features to refit $\Psi^{(t)}$, including $K$.
We select the adapter--PCA pair with highest validation pixel AUROC on $\mathcal D_{\mathrm V}$; ties favor the earliest epoch.
PCA fitting and model selection use no gradients.

Defect labels shape PCA indirectly through the encoder.
Refitting tracks updated normal features, while anchoring constrains directional drift.

\subsection{Inference}
\label{sec:inference}
Inference fixes the selected adapters and matched PCA state.
We reshape scores from Eq.~\eqref{eq:score}, resize them bilinearly to $L\times L$, and apply Gaussian smoothing ($3\times3$ kernel, standard deviation $\sigma=4$ pixels) to obtain the anomaly map $\mathcal M(I)\in\R^{L\times L}$.
The image score averages the top $\rho=0.01$ fraction of map values~\cite{anomalydino,subspacead}:
\begin{equation}
S(I)=\frac{1}{q}\sum_{j=1}^q a_{(j)},\qquad
q=\max(1,\lfloor\rho L^2\rfloor),
\label{eq:image-score}
\end{equation}
Here $a_{(j)}$ is the $j$th largest map value, $q$ the number averaged, and $\lfloor\cdot\rfloor$ the floor operation.
Omitting the positive category-wide scale $c_t$ preserves within-category AUROC and AP; min--max scaling is used only for visualization.

Perturbing one map entry by a scalar $\Delta$ changes $S(I)$ by at most $|\Delta|/q$ for fixed $q$.
For $q>1$, this gives lower worst-case sensitivity than a maximum.

\begin{table*}[t]
\caption{\textbf{Few-shot anomaly detection and localization on MVTec-AD and VisA.} The upper block reports published 4-shot results using only normal training images. The lower block compares methods under a matched protocol with four normal and four anomalous training images per category. I/P-AUC denote image/pixel AUROC, I-AP retains the published I-AUPR values, and PRO denotes AU-PRO. Values are macro-averaged percentages across categories ($\uparrow$); -- denotes an unreported metric. The matched supervised comparison reports best scores; bold marks the highest value within each block.}
\label{tab:comparison}
\centering
\begin{tabular*}{\textwidth}{@{\extracolsep{\fill}}clrrrrrrrr@{}}
\toprule
 & & \multicolumn{4}{c}{MVTec-AD} & \multicolumn{4}{c}{VisA}\\
\cmidrule(lr){3-6}\cmidrule(lr){7-10}
 & Method & I-AUC & I-AP & P-AUC & PRO & I-AUC & I-AP & P-AUC & PRO\\
\midrule
\multirow{8}{*}{\rotatebox[origin=c]{90}{\shortstack{No anomaly\\labels\\$(4,0)$}}} & SPADE~\cite{spade} & $84.80$ & $92.50$ & $92.70$ & $87.00$ & $81.70$ & $83.40$ & $96.60$ & $87.30$\\
 & PatchCore~\cite{patchcore} & $88.80$ & $94.50$ & $94.30$ & $84.30$ & $85.30$ & $87.50$ & $96.80$ & $84.90$\\
 & WinCLIP~\cite{winclip} & $95.20$ & $97.30$ & $96.20$ & $89.00$ & $87.30$ & $88.80$ & $97.20$ & $87.60$\\
 & PromptAD~\cite{promptad} & $96.60$ & $98.50$ & $96.50$ & $90.50$ & $89.10$ & $90.80$ & $97.40$ & $86.20$\\
 & IIPAD~\cite{iipad} & $96.10$ & $98.10$ & $97.00$ & $91.20$ & $88.30$ & $89.60$ & $97.40$ & $88.30$\\
 & ReMP-AD~\cite{rempad} & $96.80$ & \multicolumn{1}{c}{--} & $96.60$ & $92.80$ & $94.10$ & \multicolumn{1}{c}{--} & $97.80$ & $92.90$\\
 & AnomalyDINO~\cite{anomalydino} & $97.70$ & $98.70$ & $97.20$ & $93.40$ & $92.60$ & $92.90$ & $98.20$ & $\mathbf{94.10}$\\
 & SubspaceAD~\cite{subspacead} & $\mathbf{97.90}$ & $\mathbf{99.00}$ & $\mathbf{97.80}$ & $\mathbf{94.30}$ & $\mathbf{94.70}$ & $\mathbf{94.30}$ & $\mathbf{98.40}$ & $93.80$\\
\midrule
\multirow{4}{*}{\rotatebox[origin=c]{90}{\shortstack{Anomaly\\labels\\$(4,4)$}}} & BGAD~\cite{bgad} & $88.05$ & $92.87$ & $97.54$ & $92.80$ & $82.25$ & $82.74$ & $97.94$ & $87.23$\\
 & DRA~\cite{dra} & $91.52$ & $94.83$ & $87.00$ & $71.62$ & $87.72$ & $86.54$ & $85.20$ & $64.22$\\
 & ArcAD~\cite{arcad} & $95.94$ & $98.09$ & $97.24$ & $87.40$ & $95.45$ & $\mathbf{95.73}$ & $97.55$ & $88.24$\\
 & PRESS-AD (Ours) & $\mathbf{99.18}$ & $\mathbf{98.45}$ & $\mathbf{99.33}$ & $\mathbf{97.67}$ & $\mathbf{98.53}$ & $93.66$ & $\mathbf{99.75}$ & $\mathbf{97.78}$\\
\bottomrule
\end{tabular*}
\end{table*}

\section{Experiments}
\label{sec:experiments}

\subsection{Setup and Evaluation Protocol}
\label{sec:setup}
We evaluate all 15 MVTec-AD categories~\cite{mvtec} and all 12 VisA categories~\cite{visa}.
The normal-only block of Table~\ref{tab:comparison} reports published 4-shot results using four normal reference images per category and no anomaly supervision.
For anomaly-supervised comparisons, the normal and anomalous training counts $(n_{\mathrm N},n_{\mathrm A})$ per category are $(1,4)$, $(2,4)$, $(4,1)$, $(4,2)$, and $(4,4)$.
Anomaly training images carry pixel masks. We reserve four additional masked anomalies per category for model selection and exclude both anomaly sets from testing.
For a given shot configuration, all anomaly-supervised experiments use the same training, validation, and test images.

We use DINOv2-G with registers~\cite{dinov2,registers} at $672\times672$ input resolution and average the patch features from seven hidden states.
PCA uses a variance retention threshold of $\tau=0.99$ and is fitted to the original and 30 randomly rotated views of each normal image. We omit these rotations for transistor because incorrect part orientation is an anomaly.
Query/value LoRA uses rank 8, scale 16, and ten AdamW epochs~\cite{adamw} at learning rate $10^{-4}$.
We use margins $(m_{\mathrm A},m_{\mathrm G})=(2,1)$, loss weights $(\omega_{\mathrm G},\omega_{\mathrm F})=(0.5,5)$, mask coverage $\eta=0.01$, and regularization $\varepsilon=10^{-6}$.

We report image AUROC (I-AUC), image average precision (I-AP), pixel AUROC (P-AUC), and AU-PRO (PRO).
For our PCA variants, we compute I-AP from image anomaly scores, treating anomalous images as positives. 
Dataset scores are unweighted means across categories.
PRO integrates region overlap over false-positive rates $[0,0.3]$.
Scores are percentages.

\subsection{Matched Few-Shot Comparison}
\label{sec:main-results}
\begin{figure*}[t]
\centering
\includegraphics[pagebox=cropbox,width=\textwidth]{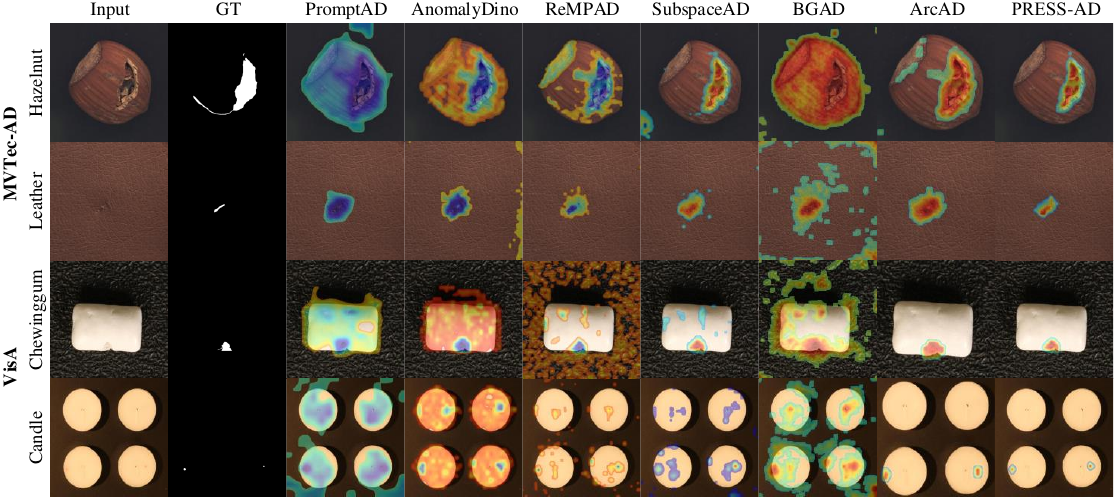}
\caption{\textbf{Qualitative comparison with representative methods.}
Normal-reference methods (PromptAD through SubspaceAD) use no target anomaly labels; BGAD, ArcAD, and PRESS-AD use anomaly supervision. GT denotes ground truth. Colors show spatial responses with independent normalization.}
\label{fig:method-qualitative}
\end{figure*}
At $(4,4)$, PRESS-AD achieves the highest I-AUC, P-AUC, and PRO among the compared supervised methods on both datasets (Table~\ref{tab:comparison}).
Relative to the strongest supervised baseline for each metric, its I-AUC improvements are 3.24 and 3.08 on MVTec-AD and VisA, respectively.
The corresponding P-AUC improvements are 1.79 and 1.81, and PRO improvements are 4.87 and 9.54.
The localization advantage therefore extends beyond pixel ranking to region coverage at low false-positive rates.
PRESS-AD also leads in I-AP on MVTec-AD, while ArcAD achieves the highest VisA I-AP (95.73 versus 93.66).

PRESS-AD maintains the highest I-AUC and P-AUC across all five shot pairs in Tables~\ref{tab:comparison} and~\ref{tab:budget}.
At $(4,1)$, it reaches 98.42\%/98.27\% I/P-AUC on MVTec-AD and 94.80\%/98.60\% on VisA.
Its advantage thus persists when either normal references or annotated anomalies are scarce.
Normal statistics define which feature deviations receive high scores, while defect annotations guide the encoder through the same criterion without separate detection heads.

\textbf{Category coverage.}
Tables~\ref{tab:category-mvtec} and~\ref{tab:category-visa} report all category-level results at $(4,4)$.
P-AUC exceeds 99\% in 23 of 27 categories, and PRO exceeds 97\% in 20. 
These results across textures, manufactured parts, and food categories are consistent with using a category-specific normal reference to guide adaptation across diverse appearances.
Since image scores pool the top 1\% of map responses, spurious normal responses may affect image ranking despite accurate localization, highlighting the importance of adequate normal-reference coverage.
\begin{table}[t]
\caption{\textbf{Category-level PRESS-AD results on MVTec-AD.}}
\label{tab:category-mvtec}
\centering
\footnotesize
\setlength{\tabcolsep}{2pt}
\begin{tabular*}{\columnwidth}{@{\extracolsep{\fill}}lrrrr@{}}
\toprule
Category & I-AUC & I-AP & P-AUC & PRO\\
\midrule
bottle & 100.00 & 100.00 & 99.58 & 98.87\\
cable & 96.68 & 93.37 & 98.63 & 93.98\\
capsule & 98.60 & 98.11 & 99.46 & 99.19\\
carpet & 99.98 & 99.93 & 99.68 & 98.61\\
grid & 99.60 & 98.97 & 99.71 & 98.89\\
hazelnut & 99.93 & 99.55 & 99.91 & 99.49\\
leather & 100.00 & 100.00 & 99.76 & 99.31\\
metal\_nut & 98.31 & 97.92 & 99.11 & 93.22\\
pill & 98.75 & 98.09 & 98.93 & 99.11\\
screw & 97.14 & 94.44 & 99.73 & 98.73\\
tile & 99.80 & 99.44 & 98.32 & 94.06\\
toothbrush & 100.00 & 100.00 & 99.68 & 98.84\\
transistor & 99.22 & 97.48 & 99.50 & 95.72\\
wood & 99.90 & 99.62 & 98.42 & 98.55\\
zipper & 99.86 & 99.80 & 99.49 & 98.41\\
\midrule
\textbf{Mean} & \textbf{99.18} & \textbf{98.45} & \textbf{99.33} & \textbf{97.67}\\
\bottomrule
\end{tabular*}
\end{table}

\begin{table}[t]
\caption{\textbf{Category-level results on VisA.}}
\label{tab:category-visa}
\centering
\footnotesize
\setlength{\tabcolsep}{2pt}
\begin{tabular*}{\columnwidth}{@{\extracolsep{\fill}}lrrrr@{}}
\toprule
Category & I-AUC & I-AP & P-AUC & PRO\\
\midrule
candle & 98.31 & 90.87 & 99.87 & 99.25\\
capsules & 97.56 & 88.78 & 99.69 & 99.19\\
cashew & 93.46 & 86.11 & 99.80 & 94.32\\
chewinggum & 99.79 & 99.09 & 99.86 & 97.85\\
fryum & 98.44 & 96.86 & 99.36 & 97.08\\
macaroni1 & 99.65 & 96.36 & 99.97 & 99.74\\
macaroni2 & 98.61 & 85.99 & 99.96 & 99.52\\
pcb1 & 99.52 & 96.69 & 99.69 & 97.72\\
pcb2 & 98.35 & 91.37 & 99.42 & 95.84\\
pcb3 & 99.44 & 95.38 & 99.75 & 95.83\\
pcb4 & 99.88 & 98.98 & 99.84 & 98.71\\
pipe\_fryum & 99.35 & 97.45 & 99.81 & 98.34\\
\midrule
\textbf{Mean} & \textbf{98.53} & \textbf{93.66} & \textbf{99.75} & \textbf{97.78}\\
\bottomrule
\end{tabular*}
\end{table}

\textbf{Qualitative comparison.}
Figure~\ref{fig:method-qualitative} illustrates the localization behavior on both datasets.
Several normal-reference methods and BGAD activate normal surfaces or background, whereas ArcAD produces more selective maps.
PRESS-AD concentrates its dominant responses around the annotated defects with fewer extraneous activations, consistent with the P-AUC and PRO gains in Table~\ref{tab:comparison}.

\begin{table*}[t]
\caption{\textbf{Results across additional shot configurations.} The $(4,4)$ results appear in Table~\ref{tab:comparison}. Shot pairs give normal/anomalous training counts per category. Values are category-macro percentages ($\uparrow$). All methods report mean scores on both datasets. Metric abbreviations follow Table~\ref{tab:comparison}. Bold marks the best values within each shot pair.}
\label{tab:budget}
\centering
\small
\setlength{\tabcolsep}{3pt}
\begin{tabular*}{\textwidth}{@{\extracolsep{\fill}}cc*{8}{c}@{}}
\toprule
 & & \multicolumn{4}{c}{MVTec-AD} & \multicolumn{4}{c}{VisA}\\
\cmidrule(lr){3-6}\cmidrule(lr){7-10}
Shots & Method & I-AUC & I-AP & P-AUC & PRO & I-AUC & I-AP & P-AUC & PRO\\
\midrule
\multirow{4}{*}{$(1,4)$} & BGAD & $75.30$ & $86.77$ & $95.16$ & $86.90$ & $68.70$ & $72.06$ & $96.91$ & $81.74$\\
 & DRA & $81.11$ & $90.09$ & $85.10$ & $68.98$ & $77.81$ & $77.34$ & $84.87$ & $62.15$\\
 & ArcAD & $94.09$ & $97.03$ & $96.80$ & $88.51$ & $90.78$ & $91.21$ & $96.52$ & $82.93$\\
 & PRESS-AD & $\mathbf{97.28}$ & $\mathbf{98.57}$ & $\mathbf{97.85}$ & $\mathbf{94.60}$ & $\mathbf{94.20}$ & $\mathbf{93.91}$ & $\mathbf{98.55}$ & $\mathbf{95.31}$\\
\midrule
\multirow{4}{*}{$(2,4)$} & BGAD & $84.28$ & $91.12$ & $97.21$ & $91.90$ & $77.10$ & $78.75$ & $97.52$ & $84.88$\\
 & DRA & $85.85$ & $92.10$ & $86.35$ & $71.01$ & $80.50$ & $80.74$ & $84.79$ & $63.41$\\
 & ArcAD & $95.05$ & $97.98$ & $97.20$ & $87.68$ & $93.72$ & $93.98$ & $97.16$ & $85.50$\\
 & PRESS-AD & $\mathbf{98.32}$ & $\mathbf{99.14}$ & $\mathbf{98.24}$ & $\mathbf{94.98}$ & $\mathbf{95.20}$ & $\mathbf{94.91}$ & $\mathbf{98.66}$ & $\mathbf{96.01}$\\
\midrule
\multirow{4}{*}{$(4,1)$} & BGAD & $85.18$ & $91.01$ & $96.60$ & $90.97$ & $80.28$ & $80.46$ & $97.42$ & $85.70$\\
 & DRA & $86.93$ & $92.85$ & $86.10$ & $64.51$ & $80.30$ & $80.22$ & $82.59$ & $53.92$\\
 & ArcAD & $96.50$ & $98.50$ & $97.50$ & $88.60$ & $94.08$ & $\mathbf{94.47}$ & $96.98$ & $84.33$\\
 & PRESS-AD & $\mathbf{98.42}$ & $\mathbf{99.13}$ & $\mathbf{98.27}$ & $\mathbf{95.34}$ & $\mathbf{94.80}$ & $94.02$ & $\mathbf{98.60}$ & $\mathbf{95.75}$\\
\midrule
\multirow{4}{*}{$(4,2)$} & BGAD & $86.35$ & $91.87$ & $96.80$ & $91.53$ & $81.25$ & $81.38$ & $97.57$ & $86.24$\\
 & DRA & $89.33$ & $94.09$ & $86.18$ & $68.15$ & $83.03$ & $82.53$ & $82.47$ & $59.26$\\
 & ArcAD & $97.16$ & $98.77$ & $97.45$ & $89.06$ & $94.42$ & $\mathbf{94.78}$ & $96.91$ & $86.86$\\
 & PRESS-AD & $\mathbf{98.45}$ & $\mathbf{99.14}$ & $\mathbf{98.27}$ & $\mathbf{95.34}$ & $\mathbf{94.97}$ & $94.23$ & $\mathbf{98.61}$ & $\mathbf{95.84}$\\
\bottomrule
\end{tabular*}
\end{table*}

\subsection{Sensitivity to Normal and Anomalous Support}
\label{sec:budget}
\begin{figure}[t]
\centering
\includegraphics[width=\linewidth]{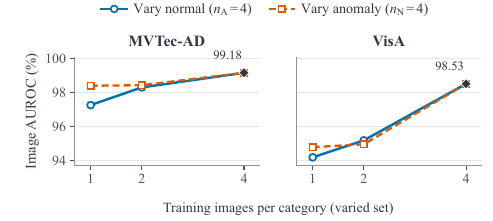}
\caption{\textbf{Sensitivity to normal and anomalous support.}
Each curve varies one training count with the other fixed at four; the diamond marks $(4,4)$. Values follow Tables~\ref{tab:comparison} and~\ref{tab:budget}. Each category has four additional anomaly validation images.}
\label{fig:joint-support}
\end{figure}
Normal and anomaly support affect different parts of PRESS-AD.
Figure~\ref{fig:joint-support} shows I-AUC increases of 1.90 and 4.33 between one and four normal images on MVTec-AD and VisA, respectively; the corresponding increases for anomalous training images are 0.76 and 3.73.
The larger differences along the normal-reference axis are consistent with the importance of normal coverage, even when defect annotations are available.

Normal images determine the PCA mean, subspace, and residual variances, whereas defect masks indicate which deviations should receive high scores during adaptation.
A legitimate normal appearance absent from the reference can produce a large residual and affect the pooled image score.
Additional normal images can improve reference coverage, while additional defect annotations guide the separation of defective regions from that reference.
The two support types are complementary: normal images characterize expected variation, while defect masks guide feature learning toward discriminative deviations.

\subsection{Whitening in Training and Inference}
\label{sec:ablation}
\begin{table}[t]
\caption{\textbf{Effects of training and inference whitening.} Rows 1--2 use four normal images per category without anomaly supervision or encoder training. Rows 3--6 use $(4,4)$ training support and four additional anomaly validation images per category. $W_{\mathrm t}$/$W_{\mathrm i}$ denote training/inference whitening. Macro percentages ($\uparrow$); highest values in bold.}
\label{tab:ablation}
\centering
\footnotesize
\setlength{\tabcolsep}{1.5pt}
\begin{tabular*}{\columnwidth}{@{\extracolsep{\fill}}*{10}{c}@{}}
\toprule
 & & & & \multicolumn{3}{c}{MVTec-AD} & \multicolumn{3}{c}{VisA}\\
\cmidrule(lr){5-7}\cmidrule(lr){8-10}
No. & LoRA & $W_{\mathrm t}$ & $W_{\mathrm i}$ & I-AUC & P-AUC & PRO & I-AUC & P-AUC & PRO\\
\midrule
1 & --- & --- & --- & $97.98$ & $97.88$ & $95.14$ & $94.71$ & $98.44$ & $95.96$\\
2 & --- & --- & $\checkmark$ & $97.92$ & $97.95$ & $95.17$ & $94.68$ & $98.49$ & $95.99$\\
\midrule
3 & $\checkmark$ & --- & --- & $97.64$ & $98.13$ & $95.14$ & $96.18$ & $98.71$ & $96.35$\\
4 & $\checkmark$ & --- & $\checkmark$ & $98.65$ & $98.54$ & $95.76$ & $\mathbf{98.55}$ & $99.54$ & $97.64$\\
5 & $\checkmark$ & $\checkmark$ & --- & $98.69$ & $98.50$ & $95.77$ & $97.97$ & $99.68$ & $97.24$\\
6 & $\checkmark$ & $\checkmark$ & $\checkmark$ & $\mathbf{99.18}$ & $\mathbf{99.33}$ & $\mathbf{97.67}$ & $98.53$ & $\mathbf{99.75}$ & $\mathbf{97.78}$\\
\bottomrule
\end{tabular*}
\end{table}

\begin{figure*}[t]
\centering
\includegraphics[width=\textwidth]{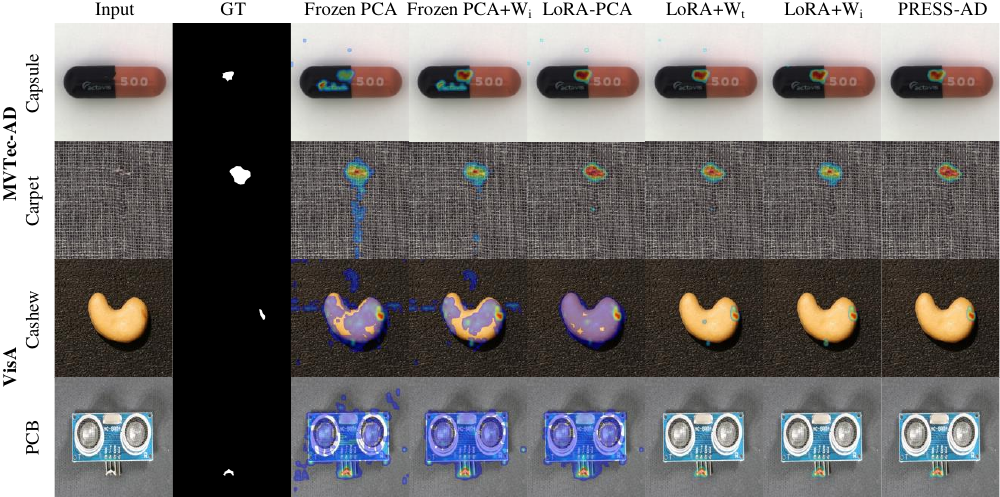}
\caption{\textbf{Qualitative comparison of PRESS-AD variants.}
Frozen variants use four normal references; LoRA variants use $(4,4)$ training support. $W_{\mathrm t}$/$W_{\mathrm i}$ denote training/inference whitening. The six variants correspond, from left to right, to rows 1, 2, 3, 5, 4, and 6 in Table~\ref{tab:ablation}. GT denotes ground truth. Colors indicate spatial responses, without a common absolute score scale.}
\label{fig:qualitative}
\end{figure*}
Table~\ref{tab:ablation} compares feature adaptation and whitening placement.
Unweighted LoRA (row 3) raises P-AUC over frozen PCA (row 1) by 0.25 on MVTec-AD and 0.27 on VisA, but changes I-AUC by $-0.34$ and $+1.47$, respectively.
Thus, adaptation with defect supervision can improve localization without uniformly improving image ranking, motivating examination of the metric used during learning and scoring.

\textbf{Inference whitening.}
For a fixed PCA state and encoder, whitening reweights residual directions before image pooling.
Comparing frozen rows 1--2, P-AUC increases by 0.07 and 0.05, while I-AUC decreases by 0.06 and 0.03 on MVTec-AD and VisA, respectively.
Residual weighting therefore changes pixel ranking without adapting the features.
Because low-variance directions receive greater weight, its effect depends on how well these directions separate defects from normal appearance.

\textbf{Training whitening.}
Inverse variance weighting changes the feature gradient in Eq.~\eqref{eq:feature-gradient}, emphasizing low-variance residual directions for equal residual magnitudes.
With unweighted inference, row 5 reports higher I-AUC/P-AUC than row 3 by 1.05/0.37 on MVTec-AD and 1.79/0.97 on VisA.
Training whitening affects predictions through the adapted features and their refitted PCA reference.
It directs the limited defect supervision toward deviations measured relative to normal variability.

\textbf{Joint whitening.}
PRESS-AD (row 6) uses the same weighting rule during adaptation and scoring.
Its $(4,4)$ scores follow Table~\ref{tab:comparison} and lead all three metrics on MVTec-AD and P-AUC/PRO on VisA.
Inference-only whitening has a slightly higher VisA I-AUC (98.55 versus 98.53).
Relative to unweighted adaptation (row 3), the I-AUC/P-AUC/PRO differences are 1.54/1.20/2.53 on MVTec-AD and 2.35/1.04/1.43 on VisA.
Training whitening shapes feature updates, whereas inference whitening defines the final residual distance; using both aligns these stages with a shared normal-variance criterion.
This alignment couples the use of defect labels during adaptation to the score used for detection.

\textbf{Spatial effects.}
Figure~\ref{fig:qualitative} illustrates how adaptation and whitening affect localization on both datasets.
Frozen PCA responds to defects and unrelated normal structures; inference whitening reduces some extraneous responses but leaves broad activations on normal surfaces.
LoRA-PCA improves spatial selectivity, yet diffuse responses remain in some examples.
Training or inference whitening narrows these responses, while PRESS-AD concentrates them around defects with fewer extraneous activations.
These observations complement the P-AUC and PRO results in Table~\ref{tab:ablation}: adapting the representation changes which appearances produce residuals, whereas residual weighting changes their contribution to the score.

\section{Discussion and Conclusion}
\label{sec:conclusion}
PRESS-AD connects defect-supervised feature adaptation with normal-reference detection through a shared PCA residual score, without a separate neural detection head.
On MVTec-AD and VisA, it achieves the highest image and pixel AUROC among the compared anomaly-supervised methods across the evaluated $(n_{\mathrm N},n_{\mathrm A})$-shot training configurations.
The analyses further highlight the complementary roles of normal-reference coverage and defect supervision, together with the influence of residual weighting on both feature adaptation and the final anomaly scores.

\textbf{Limitations.}
PRESS-AD relies on a linear reference estimated from scarce normal images, so normal appearances absent from the support set may receive high anomaly scores.
Defect-induced deviations within the retained subspace may receive weak residual scores, while whitening may amplify noise along low-variance directions.
Future work will explore adaptive residual weighting and extend PRESS-AD to more industrial inspection settings.
\clearpage
\section*{LLM Usage Statement}
ChatGPT assisted with manuscript editing and LaTeX formatting.
The authors verified all research decisions, results, and scientific claims and take full \mbox{responsibility for the paper.}

{
    \small
    \bibliographystyle{ieeenat_fullname}
    \bibliography{main}
}

\end{document}